\newcommand{\paperversion}{preprint}

\newif\ifanonymous
\newif\ifpreprint
\expandafter\def\csname version-submission\endcsname{\anonymoustrue}
\expandafter\def\csname version-preprint\endcsname{\preprinttrue}
\expandafter\def\csname version-cameraready\endcsname{}
\ifcsname version-\paperversion\endcsname
    \csname version-\paperversion\endcsname
\else
    \errmessage{Unknown paperversion "\paperversion": use submission, preprint or cameraready}
\fi

\documentclass[letterpaper, 10 pt, conference]{ieeeconf}  

\IEEEoverridecommandlockouts                              

\usepackage{amsmath} 
\usepackage{amssymb}  
\usepackage{amsfonts}
\usepackage{soul}
\usepackage{booktabs}
\usepackage{cite}
\usepackage{algorithmic}
\usepackage{algorithm}
\usepackage{siunitx} 
\usepackage{microtype}

\newcommand{\INPUT}{\item[\textbf{Input:}]}
\newcommand{\OUTPUT}{\item[\textbf{Output:}]}

\usepackage[caption=false,font=footnotesize]{subfig}
\usepackage[font=small,labelfont=bf]{caption}
\usepackage{graphicx}
\usepackage{textcomp}
\usepackage{xcolor}
\usepackage{soul}
\sethlcolor{yellow}
\usepackage{multirow}

\usepackage[hidelinks]{hyperref}
\usepackage{cleveref}
\Crefformat{figure}{#2Fig.~#1#3}
\Crefformat{algorithm}{#2Alg.~#1#3}
\Crefformat{section}{#2Sec.~#1#3}
\Crefformat{equation}{#2Eq.~#1#3}

\usepackage[normalem]{ulem}

\definecolor{fabioblue}{HTML}{ADD8E6}

\usepackage{stfloats}

\makeatletter
\let\NAT@parse\undefined
\makeatother
\hypersetup{
    colorlinks=true,     
    linkcolor=blue,      
    urlcolor=blue,       
    citecolor=blue,      
}

\title{\LARGE \bf
Learning-Based Cost Functions for Improved Autonomous Navigation in Confined Terrains
}

\unless\ifanonymous
\author{%
    \authorblockN{A.~Pollak\textsuperscript{1}, F.~Hübel\textsuperscript{1}, P.~Roth\textsuperscript{1,3},
    J.~Frey\textsuperscript{2}, C.~Cadena\textsuperscript{1} and M.~Hutter\textsuperscript{1}}
    \authorblockA{\textsuperscript{1}ETH Zurich \qquad \textsuperscript{2}Stanford University \qquad \textsuperscript{3}NVIDIA}
}
\else
\author{anonymized authors
}
\fi
\begin{document}
\bstctlcite{IEEEexample:BSTcontrol}

\makeatletter
    \let\@oldmaketitle\@maketitle
    \renewcommand{\@maketitle}{
    \@oldmaketitle
    \centering
    \ifpreprint
    {\footnotesize
    This work has been submitted to the IEEE for possible publication.\\
    Copyright may be transferred without notice, after which this version may no longer be accessible.\par}
    \smallskip
    \else
    \vspace{-2.5pt}
    \fi
    \includegraphics[width=\textwidth]{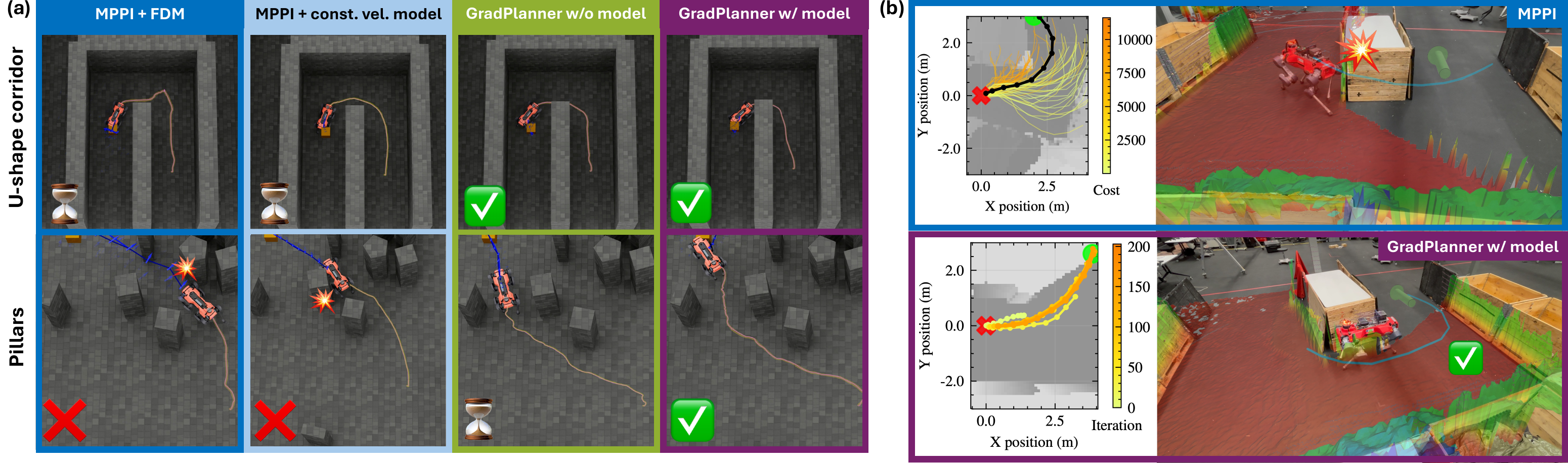}
    \captionof{figure}{Closed-loop comparison of the \textit{GradPlanner} with and without our Iterations-to-go (\textit{I2G}) model against MPPI. (a) In simulation, the \textit{GradPlanner} consistently outperforms MPPI (with FDM as well as with a constant velocity model and primitive terrain analysis) in narrow and cluttered planning scenarios. In particular, by including the \textit{I2G} model, collisions can be avoided. (b) Real-world deployments match simulation results, with the \textit{GradPlanner} succeeding in the narrow U-shape.}
    \label{fig:combined-deployment-and-results}
    \addtocounter{figure}{-1}%
    \vspace{-9.5pt}
}
\makeatother

\maketitle

\addtocounter{figure}{1}%

\thispagestyle{empty}
\pagestyle{empty}

\begin{abstract}

Navigation through confined terrains, such as narrow corridors or cluttered environments, poses a significant challenge for trajectory planners. Both gradient- and sampling-based planners depend on carefully tuned, terrain-aware cost functions to avoid local minima. 
However, designing such terms manually is brittle, environment-specific, and hard to scale.
In this work, we present a gradient-based planner that backpropagates through a learned, differentiable Forward Dynamics Model (FDM) to optimize finite-horizon action sequences for a legged robot. To reduce sensitivity to local minima without manual cost design, we introduce an Iterations-to-go (\textit{I2G}) model, a small neural network that predicts the number of solver iterations remaining until successful convergence, given the initial trajectory, a height scan, and the goal. 
We use \textit{I2G} as an auxiliary objective and differentiate it with respect to the action sequence, providing a geometry-conditioned optimization signal.
\textit{I2G} is trained without manual labels, but rather, they are automatically derived from the planner's optimization traces.
On simulation and real-world datasets, our method improves open-loop success on hard-to-reach goals by up to 54\% over Model Predictive Path Integral Control (MPPI) and up to 26\% over the improved Cross Entropy Method (iCEM) at a 250-iteration budget. In closed-loop simulation deployment in confined scenarios, the \textit{GradPlanner} with \textit{I2G} outperforms MPPI. We additionally verify this behavior on a real robot in two example scenarios. Our results suggest that optimizer-derived self-supervision is a viable and principled alternative to hand-crafted cost engineering in confined terrain navigation.
\unless\ifanonymous
\href{https://acpoll.github.io/research/learning-based-cost-functions/}{Project page}
\fi
\end{abstract}

\section{Introduction}
\label{sec:introduction}

Field robotics tasks such as inspection and search-and-rescue require precise navigation through confined environments with restricted maneuvering space and little room for recovery. Traditional sampling- and gradient-based planners often struggle in such settings, as they rely on the combination of cost terms such as goal distance, collision penalties, energy expenditure terms, and acceleration \& velocity limits. If not well-tuned or too simple, such as only relying on the $\ell_2$ goal distance, this can create local minima that trap the robot, as the planner is directed towards the goal regardless of obstructing geometry. Hand-crafted terrain analysis can alleviate this problem, but typically relies on environment-specific heuristics and extensive tuning, and can be computationally expensive~\cite{ratliff_chomp_2009,kalakrishnan_stomp_2011,wellhausen2021rough,williams_information_2017,10740919}.

Given suitable cost terms, sampling-based trajectory optimizers such as Model Predictive Path Integral Control (MPPI)~\cite{williams_model_2015} and the improved Cross Entropy Method (iCEM)~\cite{pinneri_sample-efficient_2020} generate feasible paths by sampling in either trajectory or action space. In action-space planning, these methods either rely on a simple constant-velocity assumption or require a forward dynamics model to propagate actions into future states and assess the resulting trajectory~\cite{pinneri_sample-efficient_2020,williams_model_2015}. Through larger exploration, they exhibit reduced sensitivity to local minima compared to gradient-based methods~\cite{pinneri_sample-efficient_2020}. Under a finite sampling budget, however, they may fail to discover narrow feasible regions, and standard MPPI and iCEM updates do not exploit gradients through the dynamics model, in case a differentiable one is available.
In contrast, gradient-based methods offer smoother trajectories and better local path refinement. They use local sensitivities to refine candidate solutions efficiently~\cite{ratliff_chomp_2009}. Direct backpropagation requires both the rollout model and the optimized objective to be differentiable, which can be difficult to satisfy for contact-rich analytical dynamics, collision tests, and conventional terrain-analysis modules. Even when differentiable models are available, gradient-based optimization remains sensitive to whether the objective provides informative directions through the nonconvex planning landscape.

We develop \textit{GradPlanner} using the learned forward dynamics model (FDM) for the ANYmal quadruped introduced by \textsc{Roth et al.}~\cite{roth2025fdm}. The FDM provides a differentiable mapping from action sequences to predicted future robot states and failure risks. \textit{GradPlanner} can therefore backpropagate the planning objective through the predicted trajectory to iteratively refine its action sequence.
To overcome local minima induced by uninformative costs, we use the optimizer's behavior as supervision for an auxiliary planning objective. 
For an optimization trace that successfully converges (iteration $k_{conv}$), each intermediate trajectory at iteration $k$ can be labeled by its remaining optimization iterations $k_{conv}-k$. Unsuccessful traces can be labeled with the iteration count limit, so the label measures progress toward success rather than toward an arbitrary stationary point. This information, typically discarded, provides a complementary, dense, and automatically generated label that encodes the inherent "difficulty" of the planning problem at that specific intermediate state.
The optimizer's own iterative behavior can thus be understood as a self-supervised dataset of the cost landscape.

We then train an Iterations-to-go (\textit{I2G}) model that, conditioned on the environment and the robot's initial state, learns to capture this information. As an additional differentiable cost, it provides an informative surrogate objective, replacing tuning-intensive modules and guiding the planner away from problematic local minima.
Our contributions are as follows:

\begin{itemize}
    \setlength{\itemsep}{0pt}
    \setlength{\parsep}{0pt}
    \setlength{\parskip}{0pt}
    \item A \textit{GradPlanner} based on a differentiable forward dynamics model for quadrupedal robots.
    \item A self-supervised \textit{I2G} framework that learns the underlying cost landscape directly from the gradient planner's optimization history.
    \item Benchmarking against SOTA sampling-based methods, showing superior open-loop performance by up to \textbf{54\%} (MPPI) and \textbf{26\%} (iCEM), with improved performance in closed-loop navigation within selected challenging, confined scenarios, including real-world examples with on-edge deployment.
\end{itemize}

\section{Related Work}
\label{sec:rel_work}
\subsection{Gradient- and sampling-based planners}
Gradient-based trajectory optimizers use local derivatives of explicit trajectory objectives. CHOMP~\cite{ratliff_chomp_2009} optimizes differentiable trajectory objectives, such as Signed Distance Fields (SDFs) or environment-specific geometric heuristics, as well as smoothness costs. TrajOpt~\cite{schulman_motion_2014} leverages sequential convex optimization, and uses SDFs for collision checking.
Because these methods perform local optimization, their solutions remain sensitive to initialization. CHOMP additionally considers stochastic perturbations to leave high-cost basins, while topological guidance can generate geometrically distinct guide paths for parallel trajectory optimization~\cite{zhou_robust_2020}. Such approaches introduce an auxiliary exploration or geometric-search stage, whereas our method learns guidance within the action-sequence optimization itself.

Sampling-based methods instead explore a distribution of candidate trajectories. STOMP~\cite{kalakrishnan_stomp_2011} computes trajectory updates from cost-weighted perturbations and can accommodate non-differentiable costs. MPPI~\cite{williams_model_2015} iteratively perturbs a population of action trajectories, and evaluates their costs on rolled-out paths. Similarly, iCEM~\cite{pinneri_sample-efficient_2020} repeatedly samples action sequences, selects an elite subset, and refits its proposal distribution.
Sampling beyond a single local gradient can reduce sensitivity to local minima, but provides no general escape guarantee and may fail to discover narrow feasible regions under a limited rollout budget. The effectiveness depends fundamentally on this budget and method-specific parameters, such as noise distributions, population sizes, and temperature. 
Gradient-based action optimization through learned differentiable dynamics has previously been demonstrated on robotic systems~\cite{Sukhija2023}. \textit{GradPlanner} builds on this model-based optimization paradigm; our contribution is the \textit{I2G} objective, which learns success-conditioned optimization progress and supplies additional geometry-aware gradients during action refinement.

\subsection{Learning-supplemented \& fully learned planners}
Learning can augment both sampling- and gradient-based planners through learned trajectory distributions, motion costs, diffusion-based initialization, and imitation learning~\cite{Kim-RSS-22,artplanner2023,carvalho_motion_2025,inglin2026morescalablevisualnavigation}.
These approaches learn where to search or which trajectories to prefer. In contrast, \textit{I2G} learns a differentiable, solver-conditioned progress signal from successful optimization traces.
Most closely related, c2g-HOF~\cite{huh_cost--go_2021} learns a differentiable cost-to-go surface for trajectory optimization of a robot arm, using targets computed offline by graph search which reflect the graph planner's assumptions rather than the downstream optimizer's behavior. In contrast, our labels arise from the optimizer's own operation, meaning no privileged information or additional computation is required.

End-to-end learned planners bypass explicit geometric representations. 
They use differentiable SDF supervision~\cite{Yang-RSS-23,roth2024viplanner}, expert demonstrations~\cite{shah2023vint,sridhar2023nomad}, or RL~\cite{lee_robust_2024}.
Despite their diversity, these approaches share a common design choice: They are end-to-end trained models, implicitly subsuming the modular structure we retain in our approach. This allows us to potentially swap \textit{I2G} model or FDM, while retraining from scratch is necessary for the other methods. Additionally, we retain an analytical planner framework that keeps interpretability.

\section{Problem Statement}
\label{sec:problem_statement}

\subsection{Dynamics Modeling}
To enable accurate state predictions and gradient-based trajectory refinement, we approximate the $T$-step transition function with a learned forward dynamics model $f_{\theta}$, parameterized by neural network weights $\theta$. Following the notion of~\cite{roth2025fdm}, we define the predicted sequence of states $\mathbf{S}_{1:T}$ as the tuple $(\mathbf{p},\mathbf{r})$, where $p \in \text{SE}(2)$ is the robot's pose and $r_t \in [0,1]$ is the trajectory failure risk, where $r_t=0$ and $r_t=1$ indicate risk-free and catastrophic failure, respectively. Each action in the $T$-step sequence $\mathbf{A}_{0:T-1} \in \mathbb{R}^{T \times 3}$ is defined as the linear and angular velocities in the $x, y,$ and yaw directions. The dynamics model receives observations $o_0$ and the sequence of actions, and predicts the future states $\mathbf{S}_{1:T}$: 

\begin{equation}
    \mathbf{S}_{1:T} \approx f_{\theta}(o_{0}, \mathbf{A}_{0:T-1})
\end{equation}

\subsection{Planning Objective}
The planning objective is to identify a safe, collision-free, and efficient sequence of actions $\mathbf{a}$ to navigate the robot from its current pose $\mathbf{p_0} \in \text{SE}(2)$ to a goal pose $\mathbf{g} \in \text{SE}(2)$ using only onboard sensing. Because both the FDM and the base objective, including the \textit{I2G} model, are differentiable, gradients of a cost function $\mathcal{L}$ can be propagated through the predicted rollout to refine the action sequence and minimize the cost.

\begin{equation}
    \mathbf{A}_{0:T-1}^* = \arg \min_{\mathbf{A}_{0:T-1}} \mathcal{L}(f_{\theta}(o_0, \mathbf{A}_{0:T-1}), \textbf{g})
\end{equation}

\section{Methodology}
\label{sec:method}

\begin{figure*}[t]
    \centering
    \vspace*{1.25mm}
    \includegraphics[width=\textwidth]{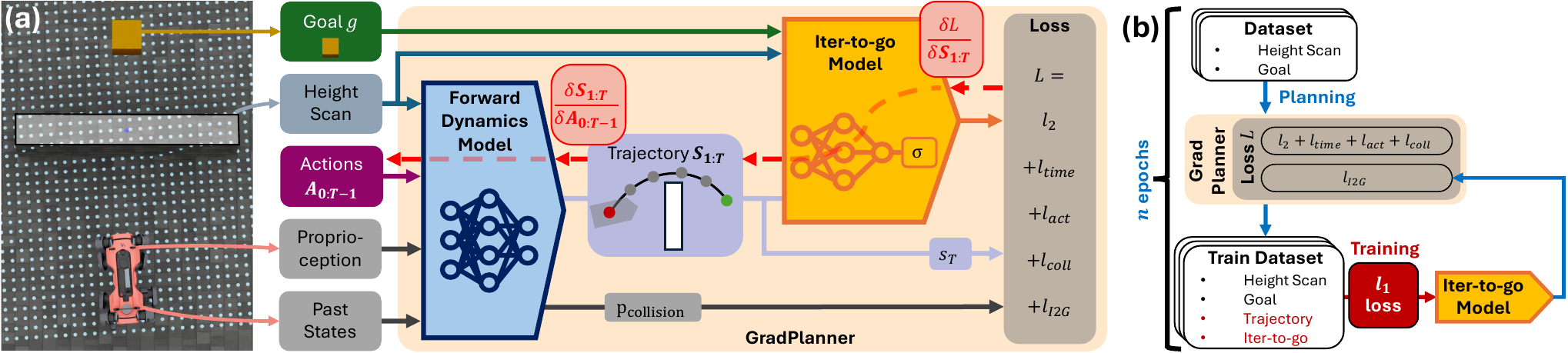}
    \caption{Framework overview. (a) The planner backpropagates the loss through FDM and \textit{I2G} model to iteratively refine the action sequence. (b) Optimization traces for height-scan-goal pairs train \textit{I2G} for the next epoch; after the first epoch, \textit{I2G} contributes to the planner loss.}
    \label{fig:method-and-training-overview}
\end{figure*}

Our \textit{GradPlanner} refines action sequences by backpropagating through a fixed, differentiable Forward Dynamics Model (FDM). We use the FDM introduced by \textsc{Roth et al.}~\cite{roth2025fdm} to predict future poses and failure risks.
We detail the planner architecture in \Cref{sec:grad_planner}.
After, we introduce the Iterations-to-go (\textit{I2G}) model as an auxiliary learned objective in Sec.~\ref{sec:i2g_model}, and present its training procedure based on the optimization traces in Sec.~\ref{sec:training}. An overview is shown in \Cref{fig:method-and-training-overview}.

\subsection{Gradient-based planner}
\label{sec:grad_planner}

\begin{algorithm}[h]
\caption{Gradient-Based Path Optimization}
\begin{algorithmic}[1]
\label{alg:grad-path-optimizer}
\INPUT Environment $\mathcal{E}$, Goal $\mathbf{g}$, FDM $f_{\theta}$, Initial Path Generator $\mathcal{G}$, Cost Function $C$, Optimizer $\mathcal{O}$, Horizon length $T$, Convergence thresholds $\varepsilon_{\text{goal}},\varepsilon_{\text{act}},\,\varepsilon_{\text{coll}}$
\OUTPUT Optimized action sequence $A^{\star}_{0:T-1}$

\STATE $S_0 \leftarrow \mathcal{E}.\textsc{Observe}()$ \hfill // height scan, proprio, past states
\STATE $A_{0:T-1} \leftarrow \mathcal{G}(S_0, \mathbf{g})$ \hfill // initial action guesses

\WHILE{not \textsc{Converged}($A_{0:T-1}$)}
    \STATE $\mathcal{O}.\textsc{ZeroGrad}()$
    \STATE $(S_{1:T}, p_{coll,1:T}) \leftarrow f_{\theta}(S_0, A_{0:T-1})$ \hfill // action rollout
    \STATE $\mathcal{L} \leftarrow C(S_{0:T}, A_{0:T-1}, \mathbf{g})$ \hfill // calculate loss
    \STATE $\mathcal{L}.\textsc{Backward}()$
    \STATE $ A_{0:T-1}  \leftarrow \mathcal{O}.\textsc{Step}()$ \hfill
\ENDWHILE

\RETURN $A_{0:T-1}$

\end{algorithmic}
\end{algorithm}

At each iteration $k$, the FDM rolls out the current action sequence $\mathbf{A}_{0:T-1}$ into a trajectory with per-step collision probabilities. Inspired by~\cite{roth2025fdm}, the base loss, including weight terms $w$, is composed of a simple $\ell_2$ distance loss towards the goal, an $\ell_{time}$ loss incentivizing reaching the goal earlier, a collision penalty $\ell_{coll}$ and penalty on large action changes $\ell_{act}$:

\begin{equation} \label{eq:loss}
    \ell_{\text{base}} = w_{\ell_2}\ell_2 + w_{\text{time}}\ell_{\text{time}} + w_{\text{act}}\ell_{\text{act}} + w_{\text{coll}}\ell_{\text{coll}}
\end{equation}
\begin{equation}\label{eq:base-loss-terms}
\scalebox{0.9}{$
\begin{aligned}
\ell_2 &= \lVert\mathbf{s}_T-\mathbf{g}\rVert_2, \\
\ell_{\text{time}} &= 1/T \ {}_{t=1}^{T}\!\sum e^{-2(t-1)/(T-1)}
    \lVert\mathbf{x}_t-\mathbf{g}\rVert_2, \\
\ell_{\text{coll}} &= \bigl(\bar r\,\mathbb{1}[\bar r>0.1]\bigr)^2 (\text{with } \bar r = 1/T \ {}_{t=1}^{T}\!\sum r_t), \\
\ell_{\text{act}} &=
 \left\|\frac{[\operatorname{softplus}(\boldsymbol\beta\odot(\mathbf d-\mathbf b))-\log 2]_+}
 {\boldsymbol\beta}\right\|_2^2 \\
&&\llap{$\displaystyle \text{with } \mathbf d = \max_{1\leq t<T}|\mathbf a_t-\mathbf a_{t-1}|$}
\end{aligned}
$}
\end{equation}
where $\mathbf b = [0.8, 0.4, 1]$ sets the allowed action changes, and $\boldsymbol\beta = [50, 100, 30]$ controls the barrier sharpness. This penalizes actions outside the FDM's training distribution, which is necessary to prevent the planner from exploiting inaccuracies in the FDM's prediction. Further, collision thresholding at $0.1$ allows to tolerate the low baseline probabilities inherent to the model. The loss terms have been designed with differentiability in mind, as the \textit{GradPlanner} works by backpropagating gradients through the FDM and using by the Adam optimizer~\cite{Kingma_2015_adam} to update actions until the iteration limit is reached, or the convergence criteria with tolerances $\varepsilon$ are met:
\begin{equation}
    \textstyle \underbrace{\|\tilde{s}_T - \mathbf{g}\| < \varepsilon_g}_{\text{goal reached}} \wedge 
    \underbrace{\|\Delta \mathbf{a}\| < \varepsilon_a}_{\text{actions stable}} \wedge 
    \underbrace{\max \mathbf{p}_{\text{coll}} < \varepsilon_c}_{\text{safety}}
\end{equation}
An algorithmic overview of the planner is shown in \Cref{alg:grad-path-optimizer}, detailing a single optimization step. Actions are initialized as goal-directed velocity commands under a constant-velocity model assumption, with additive noise on the target position (initial goal position randomization) to seed a diverse population of initial trajectories.

\subsection{Iter-to-go (\textit{I2G}) Model}
\label{sec:i2g_model}

As the goal-driving factor for the \textit{GradPlanner} is the $\ell_2$ norm, it still suffers from local minima issues, as detailed earlier.
To mitigate this issue, we introduce the iterations-to-go label, serving as a proxy for the difficulty of reaching the goal from a given intermediate trajectory. For example, a trajectory geometrically close to a feasible path requires few remaining iterations, while one trapped behind an obstacle requires many. We keep optimizer-specific factors such as initialization and learning rate constant across scenarios. Consequently, label variation is dominated by the geometric relationship between trajectory, obstacles, and goal.

We define the model's target as the \textit{relative iterations-to-go}, meaning the fraction of optimization effort remaining, normalized per scenario by the total iterations the planner took. Predicting this normalized quantity rather than a raw count ensures a well-scaled and consistent target variable regardless of the absolute training iteration budget.

As input, the model receives an environmental height scan (subject to occlusions and noise), the FDM-predicted trajectory ($T=10$, as in~\cite{roth2025fdm}), and the goal pose. It consists of two parallel input branches: a CNN for the height scan and an MLP for the full trajectory and goal coordinates. The resulting feature vectors are concatenated and passed into a joint MLP with a sigmoid output head, producing the relative iterations-to-go estimate $\ell_{\text{I2G}}$. This is combined with the default gradient planner loss:
\ifanonymous\par\fi 
\begin{equation}
\ell_{\text{total}} = \ell_{\text{base}} + w_{\text{I2G}} \cdot \ell_{\text{I2G}}
\end{equation}

\subsection{\textit{I2G} model training}
\label{sec:training}

\Cref{fig:method-and-training-overview} \textup{(b)} shows the training process for the \textit{I2G} model: Initially, a \texttt{Dataset} consisting of height scan/goal combinations (``planning scenarios'') is passed to the \textit{GradPlanner} for planning. In the first epoch, the planner works with trivial loss components (\Cref{eq:loss}) only. During planning, we capture snapshots of the trajectories and iteration count. After convergence, we can then label intermediate trajectories retroactively with their iterations-to-go, which results in an augmented \texttt{Train Dataset}, which, in addition to height scans and corresponding goals, now also contains trajectories and their respective I2G score.
The augmented \texttt{Train Dataset} trains the \textit{I2G} model, is then discarded and regenerated in the next epoch. From the second epoch onward, the preceding epoch's model contributes to the \textit{GradPlanner} loss. Thus, \textit{I2G} training is ``closed-loop'', meaning it directly contributes to the generation of the \texttt{Train Dataset} on which it is subsequently updated.

\subsubsection*{Normalization}
\label{sec:normalization}
To maintain a stable training signal across epochs, we normalize each scenario's I2G labels by the total number of iterations the planner took in that instance, yielding a per-scenario relative label in $[0,1]$. Normalizing by the planner's maximum iteration budget instead would cause the label distribution to shrink as the model improves the planner's convergence speed, resembling a form of target shift that progressively weakens the training signal~\cite{khakhar_neural_2023}. The sigmoid output head of the \textit{I2G} model naturally accommodates this $[0,1]$ target range.
For scenarios where the planner does not converge within the iteration budget, all snapshots are still included with their I2G labels computed as normal, relative to the final (unconverged) iteration. These samples provide the model with examples of high-cost trajectories, teaching it to assign large I2G values to geometrically difficult configurations.

A distribution shift of the input trajectories between epochs remains, as the planner's behavior evolves under the model's changing influence. This moving-target behavior is similar to well-known dynamics in deep learning, such as the non-stationary value targets in actor-critic reinforcement learning and the adversarial feedback loop in generative adversarial networks. While we do not provide formal convergence guarantees for this closed-loop procedure, we observe stable training across all runs. The test-set success rate increases monotonically over epochs (\Cref{fig:final-metrics}) and the model loss does not diverge. We attribute this to two factors: per-scenario normalization prevents label collapse, and regenerating training data each epoch ensures consistency between the model's current effect on the planner and the data it trains on.

\section{Experiments \& Results}
\label{sec:experiments}

\subsection{Datasets}
\label{sec:datasets}

\begin{figure*}
\newlength{\customheight}
\setlength{\customheight}{5.25cm}

\captionsetup[subfloat]{margin=0.1cm}

\centering
\subfloat[''Default'' randomized terrain FDM simulation dataset with primitive goal generation]{%
    \begin{tabular}{@{}c@{}}
    \hspace*{5mm}\includegraphics[width=3.65cm]{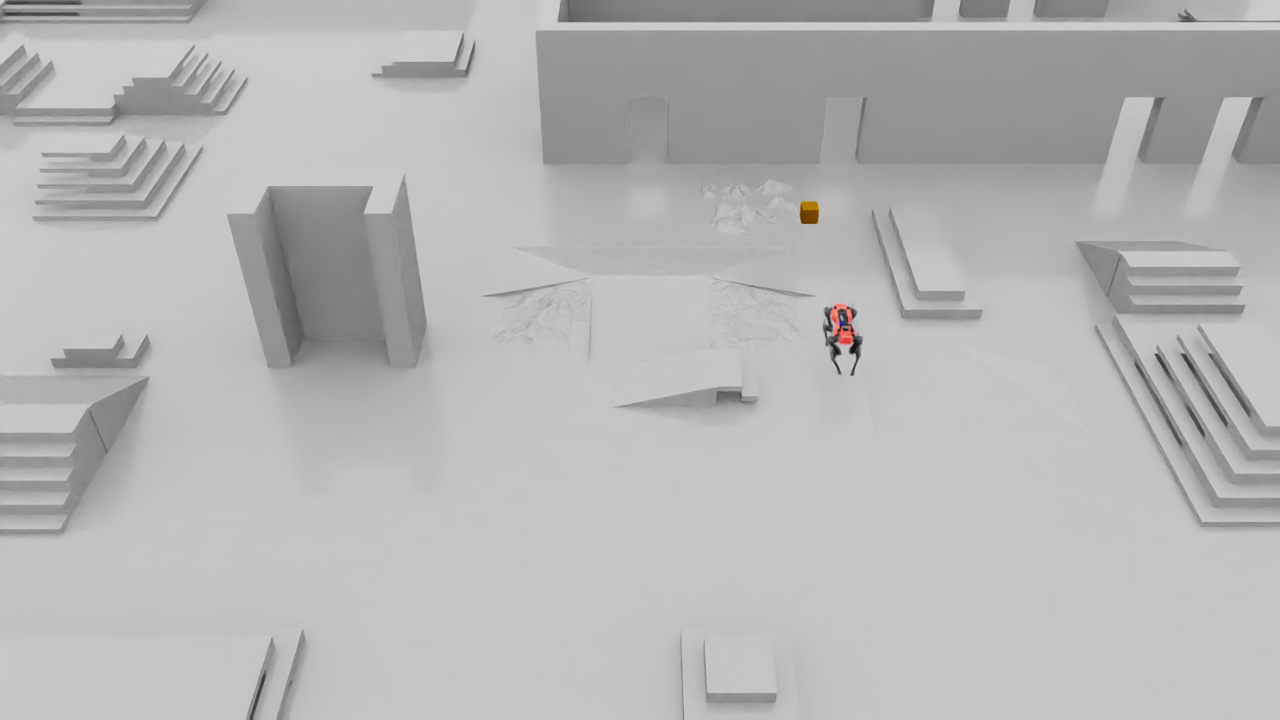} \\
    \includegraphics[height=\customheight]{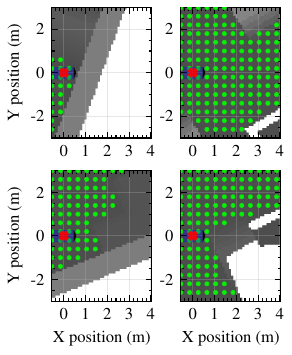}
    \end{tabular}
    \label{fig:default-training-dataset}
}
\hspace{\fill}
\subfloat[Maze FDM simulation dataset with primitive goal generation]{%
    \begin{tabular}{@{}c@{}}
    \includegraphics[width=3.65cm]{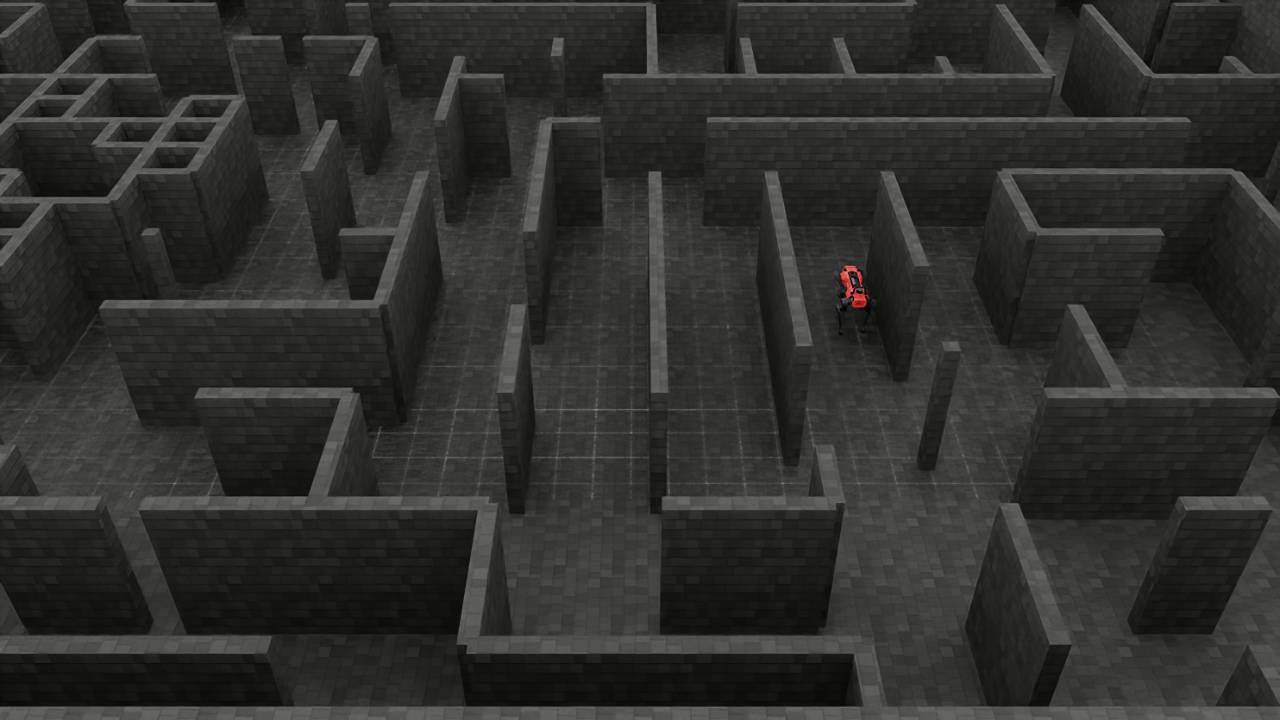} \\
    \includegraphics[height=\customheight]{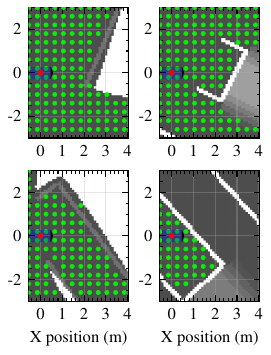}
    \end{tabular}
    \label{fig:maze-training-dataset}
}
\hspace{\fill}
\subfloat[Teleoperation dataset with extracted goal]{%
    \begin{tabular}{@{}c@{}}
    \includegraphics[width=3.65cm]{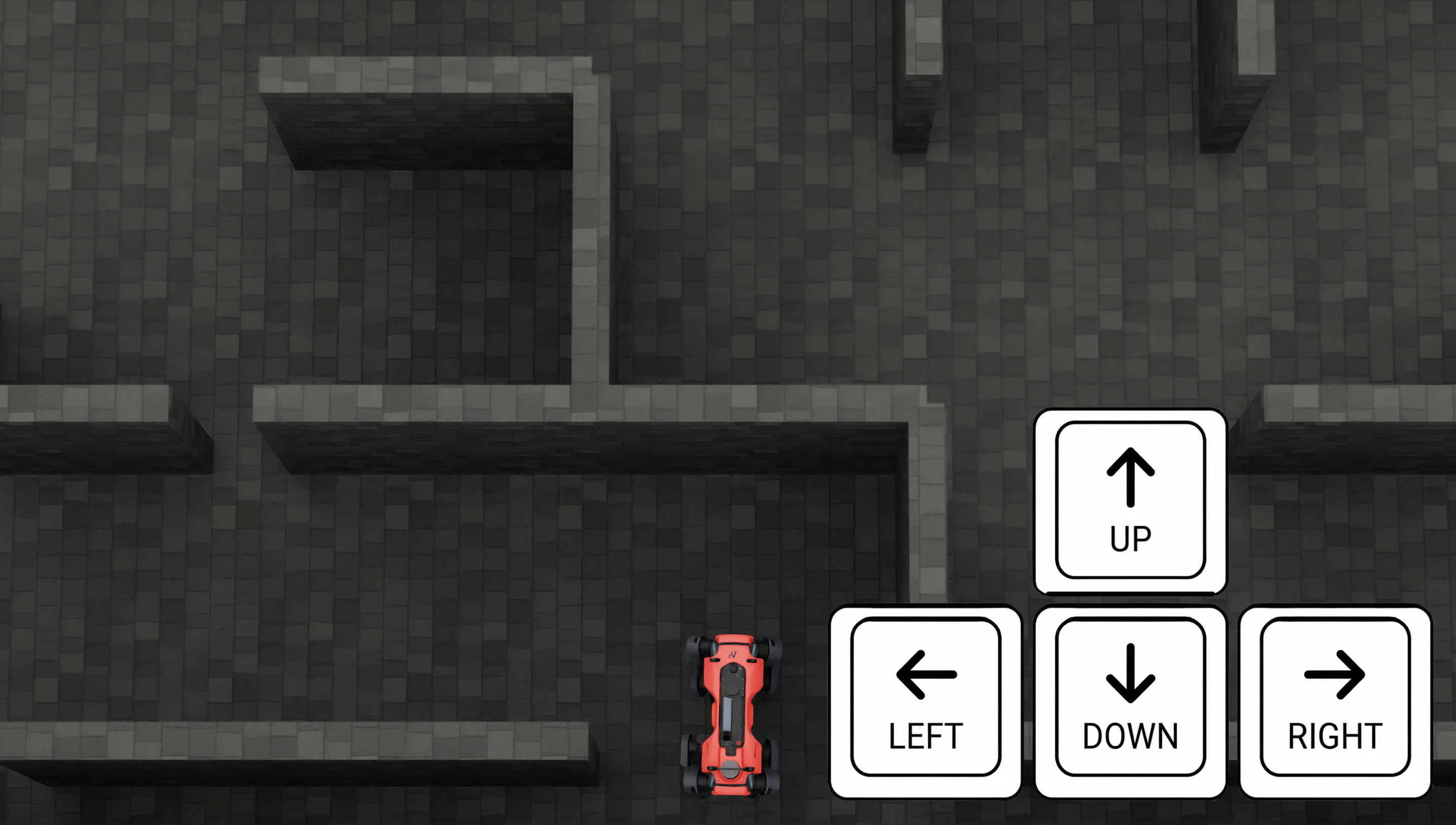} \\
    \includegraphics[height=\customheight]{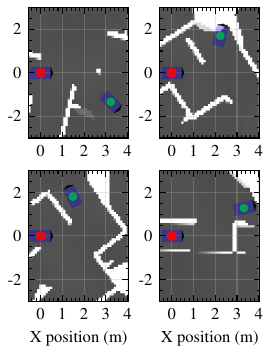}
    \end{tabular}
    \label{fig:manual-dataset}
}
\hspace{\fill}
\subfloat[GrandTour dataset with extracted goal]{%
    \begin{tabular}{@{}c@{}}
    \includegraphics[width=3.65cm]{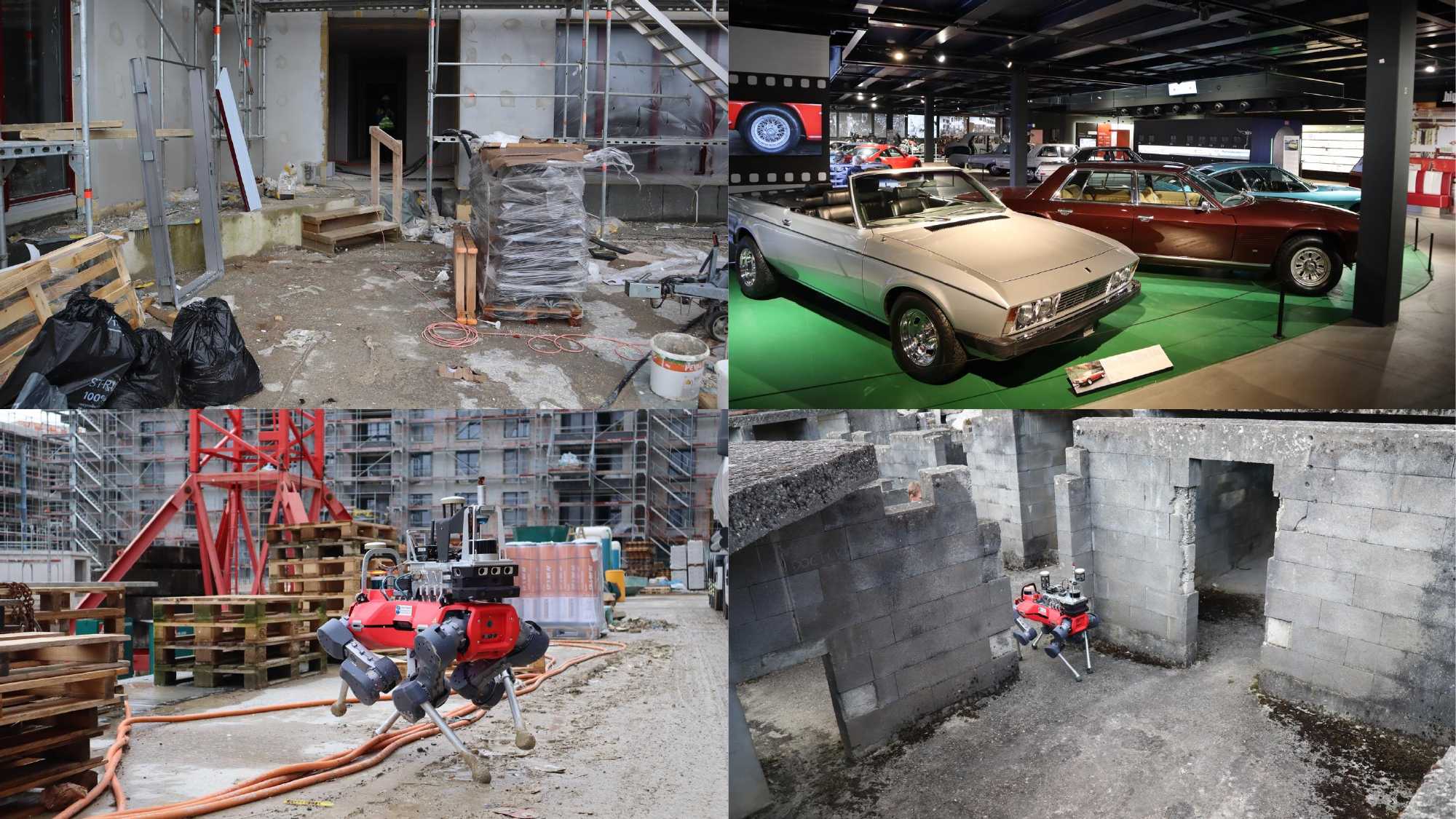} \\
    \includegraphics[height=\customheight]{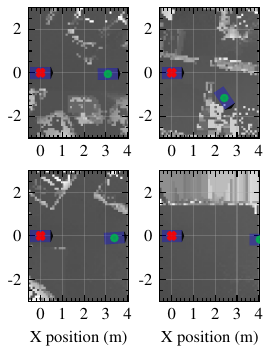}
    \end{tabular}
    \label{fig:real-world-dataset}
}

\caption{Overview of the datasets used for training and evaluation. Start position denoted in red, goal positions in green.}
\label{fig:datasets}
\end{figure*}

\textbf{Simulation dataset:}
We adopt the data generation approach proposed by \textsc{Roth et al.}~\cite{roth2025fdm} to produce synthetic training data, which was used for FDM training and is now used for the \textit{I2G} model. For the latter we extract the height scans and post-process them to augment the data with additional goals. We select goals by performing a simple reachability check using Breadth-First Search and a clearance check at the destination for a grid of potential goal positions, using a primitive terrain analysis. This makes training data generation cost-effective while naturally including infeasible goals, which have proven to be valuable failure-case examples that teach the model robustness at deployment time.
These datasets are generated for two different FDM training scenarios (please refer to~\cite{roth2025fdm} for details), visualized in \Cref{fig:default-training-dataset,fig:maze-training-dataset}. Default and maze terrain data are combined to form the final simulation dataset. The data exported from Isaac Lab~\cite{nvidia_isaac_2025} contain occlusions and added noise to approximate real-world data.
The simulation dataset is separated into train and test subsets ($80\%$/$20\%$ split) before commencing training.

\textbf{Teleoperation dataset:}
The primitive goal generation described in \Cref{sec:datasets} also generates dynamically infeasible goals. 
To obtain an evaluation dataset only containing verified reachable goals, we collect trajectory information during teleoperation by a human expert in simulation, from which we can derive dynamically feasible goals. This allows evaluating planning performance in challenging environments and hard planning situations (\Cref{fig:manual-dataset}).

\textbf{GrandTour dataset:}
To further verify the real-world capabilities of \textit{I2G} to improve planning, we evaluate on real-world data from the GrandTour dataset\footnote{\url{https://grand-tour.leggedrobotics.com/dataset}}~\cite{Frey-Tuna-Fu-RSS-25}. Specifically, we primarily use indoor missions within this dataset that contain walls, narrow corridors, and hard-to-maneuver scenarios. As a real-world dataset, it contains genuine noise experienced in depth sensing and imperfect state estimation. Thus, it provides a realistic test of the model's robustness beyond the simulation domain. The goals were generated in a similar way to the manual dataset, which again ensures feasibility and allows to easily obtain large amounts of suitable data from the recordings ( \Cref{fig:real-world-dataset}).

Our experiments  answer the following three questions to showcase the merit of our \textit{GradPlanner} and \textit{I2G} model:
(\textcolor{orange}{\texttt{Q1}}) Does the learned cost component improve the \textit{GradPlanner}'s open-loop performance and how does it compare to benchmarks methods?
(\textcolor{orange}{\texttt{Q2}}) Does the learned cost component produce interpretable predictions?
(\textcolor{orange}{\texttt{Q3}}) How does the \textit{GradPlanner} compare to benchmarks methods in closed-loop deployment in simulation and the real world?

\subsection{Quantitative evaluation}

\subsubsection{Evaluation metrics}
\label{sec:evaluation-metrics}
\begin{itemize}
    \setlength{\itemsep}{0pt}
    \setlength{\parsep}{0pt}
    \setlength{\parskip}{0pt}
    \item \textbf{Success Rate (SR)}: ratio of goals reached within the iteration limit.
    \item \textbf{Hard Goals SR}: success rate on the subset of goals for which initial planning without the iter-to-go model took $\geq 90\%$ of the iteration limit (including unreached goals). This represents the subset of hard goals.
    \item \textbf{Mean Iterations}: mean number of iterations.
\end{itemize}

\begin{figure}
    \centering
    \includegraphics[width=\linewidth]{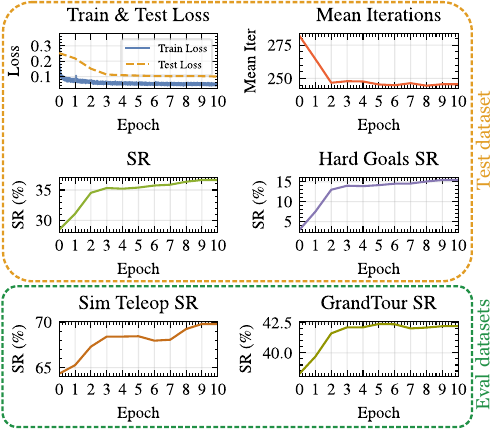}
    \caption{The development of key metrics during training and open-loop planner evaluation over training epochs.}
    \label{fig:final-metrics}
\end{figure}

We train on $20$k planning scenarios and record optimization trace snapshots every $5$ iterations, yielding approximately $1$M iterations-to-go labeled trajectory-goal pairs per epoch. The used loss weights are $w_{\ell_2}=1.5$, $w_{\text{time}}=1.25$, $w_{\text{act}}=10^4$, $w_{\text{coll}}=200$, and $w_{\text{I2G}}=5$. The model is trained for approximately $4.7$k gradient steps per epoch using the Adam optimizer at a learning rate of $0.001$. Training and evaluation take $9$h on three RTX 3090 GPUs, including $3$h for easy goal removal (see \Cref{sec:singe-shot-planner-comparison}); near-convergence is reached at epoch $3$ after $2$ additional hours. \Cref{fig:final-metrics} shows the planner's performance evolving over training epochs, with the entry at epoch $0$ denoting the performance without iter-to-go model. All metrics improve over training, with the planner's success rate rising across test and evaluation datasets (\textcolor{orange}{\texttt{Q1}}).
Notably, a success rate improvement on hard goals of 90\% exceeds the improvement across all goals, indicating that the iter-to-go model contributes specifically in geometrically difficult planning situations. The concurrent reduction in mean iteration count further demonstrates the model's benefit even for easier-to-reach goals, where it accelerates convergence.
The performance gain on the GrandTour dataset is less pronounced, likely because of the mostly straight paths and consequently easier goals, which leave less room for performance gains.

\subsection{Optimization Behavior}
\subsubsection{Qualitative scenarios}
\begin{figure}
    \centering
    \centering
    \vspace*{0.5mm}
    \subfloat{\includegraphics[width=\linewidth]{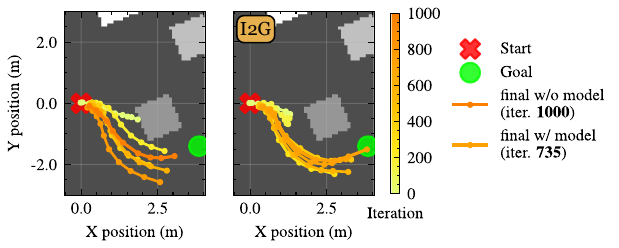}}\\
    \hfill
    \vspace*{-8mm}
    \subfloat{\includegraphics[width=\linewidth]{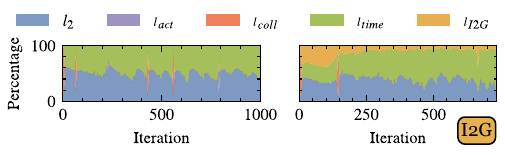}}\\
    \caption{Intermediate trajectories \& cost component development over iterations for a goal that \textbf{converged only with learned cost}. Without \textit{I2G} (left) and with \textit{I2G} (right).}
    \label{fig:newly-converged-goal}
\end{figure}

\begin{figure}
    \centering
    \centering
    \subfloat{\includegraphics[width=\linewidth]{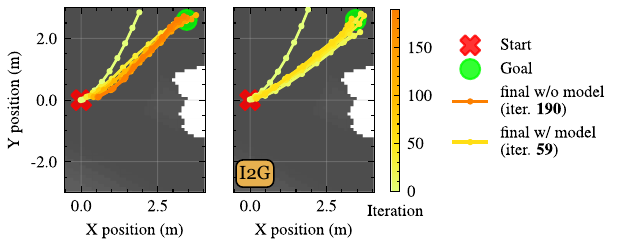}}\\
    \hfill
    \vspace*{-8mm}
    \subfloat{\includegraphics[width=\linewidth]{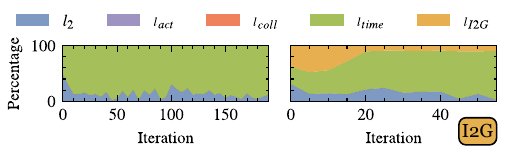}}\\
    \caption{Intermediate trajectories and cost component development over iterations for a goal that saw a significant \textbf{reduction in convergence iterations}. Without \textit{I2G} (left) and with \textit{I2G} (right).}
    \label{fig:iterations-improved-goal}
\end{figure}

To visualize the planner's performance on selected scenarios, we plot the optimization progress over iterations for two distinct cases (see \Cref{fig:newly-converged-goal,fig:iterations-improved-goal}), where the upper plots visualize intermediate trajectories from the optimization, while the lower plots show the corresponding composition of the total cost.

\textbf{Newly converged:}
\Cref{fig:newly-converged-goal} visualizes the optimization for a goal that was only reached once the learned component was added. The learned cost guides the optimization around the obstacle, apparent from the learned cost component being significantly reduced right at the beginning, together with the path simultaneously moving away and around the obstacle. At this point, the learned cost share diminishes and the trivial cost components guide the optimization to the goal (\textcolor{orange}{\texttt{Q1}}).

\textbf{Accelerated convergence:} In \Cref{fig:iterations-improved-goal}'s navigation scenario, the goal can already be reached without \textit{I2G}, but adding it reduces the required iteration number. Given the cost composition, it is apparent that the learned cost quickly guides the trajectory toward the goal region (\textcolor{orange}{\texttt{Q1}}).

\subsubsection{Cost \& gradient landscapes}
We expect to train a learned component that guides the optimization around obstacles and towards the goal, even in scenarios where the straight path to the goal is obstructed by obstacles. To visualize this, we plot the resulting cost landscape produced by the iter-to-go model. This requires querying the model for its iter-to-go prediction on datapoints consisting of height scan, goal and trajectory for a grid of feasible locations on the height scan ("intermediate goals"). 
In order to match the distribution of trajectories seen during training, 
we use a primitive Reeds-Shepp path planner based on the implementation by Sakai~et~al.~\cite{sakai_pythonrobotics_2018}, which generates trajectories that respect rudimentary robot dynamics.

\begin{figure}
    \centering
    \subfloat{\includegraphics[width=.5\linewidth]{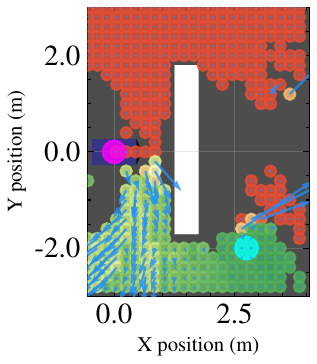}}
    \hfill
    \subfloat{\includegraphics[width=.5\linewidth]{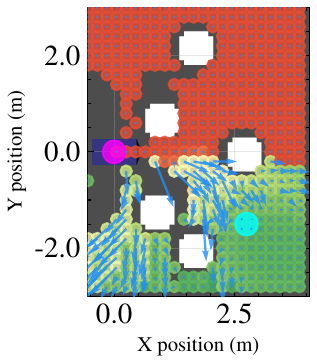}}
    \caption{Resulting cost landscapes with overlaid gradient fields on two prototype scenarios: in-distribution, similar to the training dataset (left) and out-of-distribution (right). Green/red denotes low/high predicted \textit{I2G}.}
    \label{fig:cost-gradient-landscapes}
\end{figure}

\Cref{fig:cost-gradient-landscapes} visualizes the resulting cost landscapes for two prototype scenarios. In addition, we plot the gradient directions from the iter-to-go model output for the last step of each trajectory. Except for some artifacts, both exhibit a higher-level planning intuition. Consequently, the learned cost clearly represents a gradient towards the goal that goes beyond a simple $\ell_2$ distance (\textcolor{orange}{\texttt{Q2}}).
Furthermore, the height scan in \Cref{fig:cost-gradient-landscapes} (right-side) was manually crafted and lies outside the distribution of the training dataset, yet the iter-to-go model produces sensible predictions.

\subsection{Planning Comparison}
\subsubsection{Single-shot comparison over iteration budgets}
\label{sec:singe-shot-planner-comparison}

\begin{figure}[h]
    \centering
    \includegraphics[width=1\linewidth]{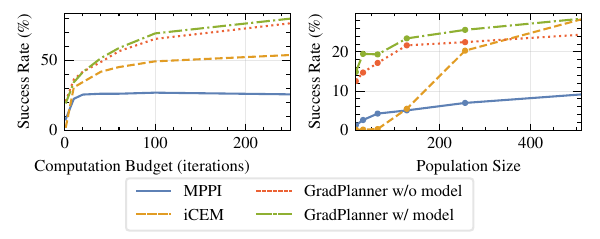}
    \caption{Left: Planner comparison over iteration budget with default population sizes (MPPI: $512$, iCEM: $512$, \textit{GradPlanner}: $20$). Right: Comparison over population size at a constant iteration budget of $40$.}
    \label{fig:benchmark-comparison}
\end{figure}

We evaluate the gradient-based planner against iCEM~\cite{pinneri_sample-efficient_2020} and MPPI~\cite{williams_model_2015}. \Cref{fig:benchmark-comparison} shows the planners' single-shot performance across increasing iteration budgets and population sizes on the combined default and maze simulation test dataset described in \Cref{sec:datasets}. 
For these experiments, we employ easy goal removal (characterized by a \textit{GradPlanner} convergence iteration count below $50$ iterations), as these largely dominate the dataset and do not represent the planning scenarios this method is aiming to improve.
Several insights are apparent: The ablation over iteration budgets (\Cref{fig:benchmark-comparison}, left) shows that the \textit{GradPlanner} outperforms both benchmarks. Further, it demonstrates the merit of \textit{I2G} by achieving a higher success rate than the default \textit{GradPlanner}, starting around $40$ iterations. Additionally, the population size ablation (\Cref{fig:benchmark-comparison}, right) shows that the \textit{GradPlanner} is able to match or beat MPPI and iCEM across population sizes, particularly at low values (\textcolor{orange}{\texttt{Q1}}).

\subsubsection{Closed-loop simulation deployment}
We compare our method against MPPI in multiple qualitative scenarios (\Cref{fig:combined-deployment-and-results}), running MPPI with either the FDM or a constant velocity model \& primitive terrain analysis. In the case of the U-shape corridor, \textit{I2G} outperforms MPPI, while in the Pillars scenario, only the \textit{GradPlanner} with \textit{I2G} reaches the goal consistently (\textcolor{orange}{\texttt{Q3}}).

\subsubsection{Closed-loop real-world deployment}
\label{sec:real-world-deployment}
\begin{figure}[t]
    \centering
    \vspace*{1.5mm}
    \includegraphics[width=\linewidth]{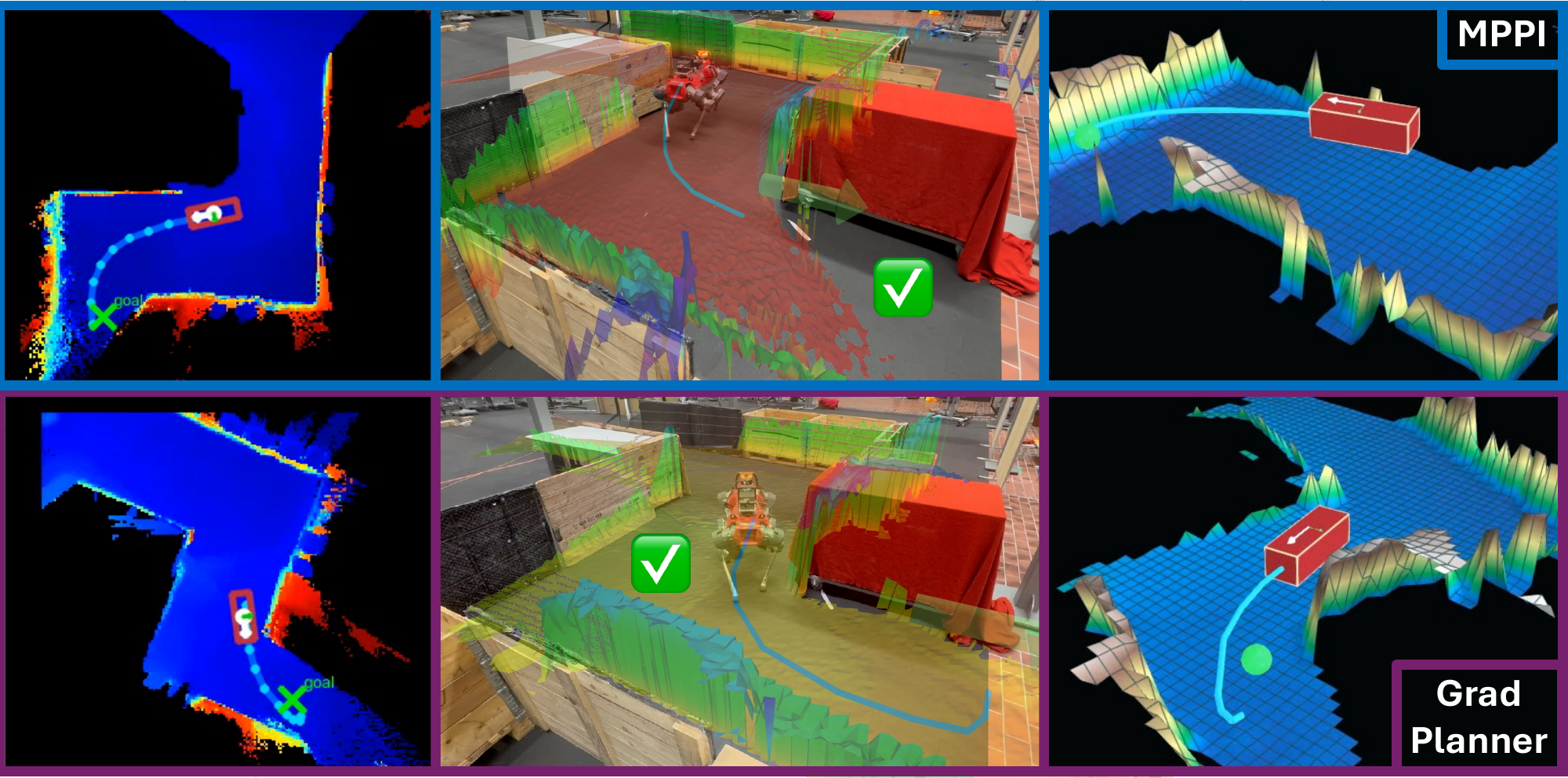}
    \caption{Real-world deployment in the S-shape scenario: Both planners succeed, matching the simulation results.}
    \label{fig:real-world-deployment-screenshots}
\end{figure}

On a real ANYmal-D robot, we reproduced both \textit{GradPlanner} and MPPI simulation behavior. The \textit{GradPlanner} reached the U-shape goal where MPPI failed (\Cref{fig:combined-deployment-and-results}), while \Cref{fig:real-world-deployment-screenshots} shows how both planners succeeded in the S-shape (\textcolor{orange}{\texttt{Q3}}). On edge on a Jetson Orin, \textit{GradPlanner} and MPPI run at $\sim 0.45$Hz and $\sim 0.7$Hz, respectively. While deployment was already feasible for us, we expect this gap to become even less relevant as newer, faster hardware becomes available.

\subsection{Optimizer Ablations}

\begin{figure}[t]
    \centering
    \vspace*{1.5mm}
    \includegraphics[width=\linewidth]{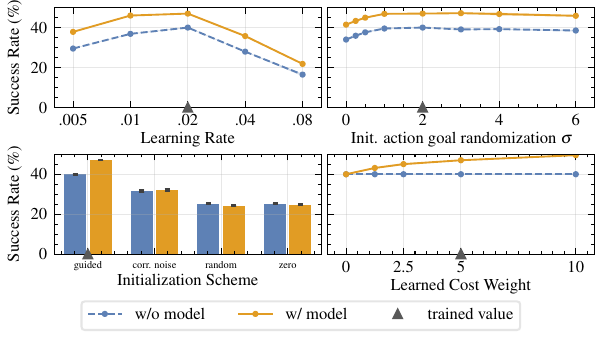}
    \caption{Optimizer sensitivity: \textit{I2G} requires in-distribution initial actions to retain performance, while being robust to other parameters.}
    \label{fig:sensitivity-analysis}
\end{figure}

\subsubsection{Optimizer sensitivity analysis}
\Cref{fig:sensitivity-analysis} visualizes the impact of the four hyperparameters that significantly affect optimizer performance: optimizer learning rate, initial goal randomization, learned cost weight and action initialization scheme. Performance is robust to the first three, both with and without \textit{I2G}. However, \textit{I2G}'s merit is tied to the action initialization scheme used during training. This is likely because the scheme strongly shifts the action distribution, essentially querying \textit{I2G} out of distribution.

\subsubsection{Cross-optimizer ablation}
\begin{figure}[h]
    \centering
    \includegraphics[width=\linewidth]{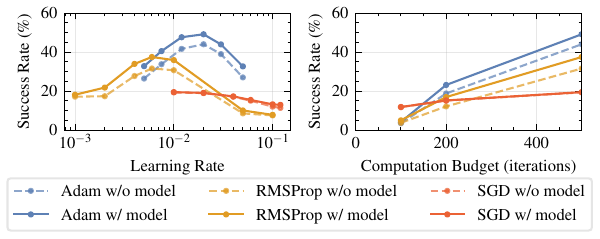}
    \caption{Cross-optimizer ablation: RMSProp retains the Adam-trained \textit{I2G} gain, while SGD performs worse with and without \textit{I2G}.}
    \label{fig:cross-optimizer-ablation}
\end{figure}

\Cref{fig:cross-optimizer-ablation} tests how an Adam-trained \textit{I2G} model transfers to other optimizers. 
The success-rate gain transfers to RMSProp~\cite{tieleman2012rmsprop} across computation budgets, but the model collapses with SGD. However, SGD's performance is low overall.

\subsubsection{Cross-terrain ablation}
\begin{figure}[h]
    \centering
    \includegraphics[width=\linewidth]{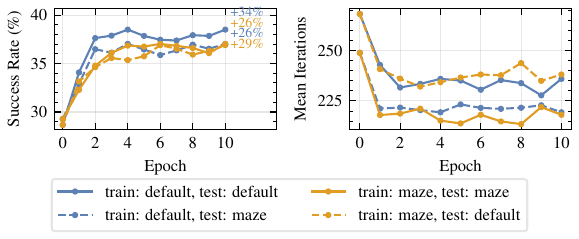}
    \caption{Cross-terrain ablation: \textit{I2G} generalizes across terrain types.}
    \label{fig:cross-terrain-ablation}
\end{figure}

To investigate how specific \textit{I2G} model performance is to a terrain type, \Cref{fig:cross-terrain-ablation} visualizes the performance difference when the optimizer is trained and evaluated on a hold-out set from the training terrain type versus an out-of-distribution one. \textit{I2G} improves relative performance by about $30\%$ in every case, suggesting that it exploits terrain-invariant features.

\ifanonymous
\addtolength{\textheight}{-1.cm}   
\fi

\subsubsection{Early-stage ablation}
\begin{figure}[h]
    \centering
    \vspace*{2.mm}
    \includegraphics[width=\linewidth]{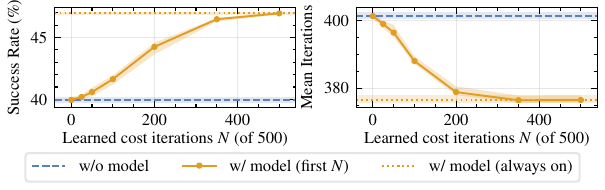}
    \caption{Early-stage ablation: The success rate improves most near the middle of the iteration budget.}
    \label{fig:early-stage-ablation}
\end{figure}

Applying the \textit{I2G} loss only for the first $N$ iterations shows that most success-rate gains occur mid-budget, while mean iterations decrease earlier on already (\Cref{fig:early-stage-ablation}).

\section{Discussion}
\label{sec:discussion}
We propose a novel gradient-based planner that leverages a neural FDM to enable backpropagation and thus, gradient-informed iterative optimization of the action set.

Furthermore, we introduce the \textit{I2G} model, which provides a learned loss component that increases the planner's success rate, particularly in difficult planning situations, and lowers the average number of iterations until convergence. We propose a self-supervised training scheme for the model that does not require manually labeled data by using the iterations-to-go surrogate target.

Finally, we benchmark against the two established sampling-based methods, MPPI and iCEM, with the gradient-based planner outperforming both in single-shot success rate and matching or beating MPPI's performance on a real robot.

\subsection{Limitations \& Future Work}
Future work will involve scaling up training, as generating training data is inexpensive through the combination of scenario simulations in IsaacLab and the primitive goal generation described in \Cref{sec:datasets}. 
Generation of diverse simulation environments remains an open problem.
As the method relies entirely on the predictions of the FDM, it is required to invest further research into making the model's predictions as accurate as possible.

\section*{ACKNOWLEDGMENT}
\unless\ifanonymous
This research was supported by grants from NVIDIA (utilized NVIDIA A6000 GPUs) and by the Swiss National Science Foundation (SNSF) as part of project No.227617. Further funding from armasuisse Science and Technology has been received, and the work has been conducted as part of ANYmal Research.
AI tools (OpenAI Codex and Anthropic Claude) were used for research and plotting code.
\else
AI tools (OpenAI Codex and Anthropic Claude) have been used for research and plotting code.
\fi

\bibliographystyle{IEEEtrans}
\bibliography{references}

\end{document}